\documentclass{ieeeaccess}
\usepackage{cite}
\usepackage{amsmath,amssymb,amsfonts}
\usepackage{bm}
\usepackage{graphicx}
\usepackage{textcomp}

\usepackage{algorithm}
\usepackage{algpseudocode}

\usepackage{tabularx}  % For creating tables with adjustable column widths
\newcolumntype{L}[1]{>{\raggedright\arraybackslash}p{#1}} % Left-aligned fixed-width column, e.g. L{2cm}
\newcolumntype{R}[1]{>{\raggedleft\arraybackslash}p{#1}} % Right-aligned fixed-width column, e.g. R{2cm}
\usepackage{pifont} % For symbols
\usepackage[table,xcdraw]{xcolor} % Colors for tables (loads xcolor with table option)
\usepackage{colortbl} % Table coloring
\usepackage{float} % For figure/table positioning
\usepackage{setspace} % Line spacing adjustments
\usepackage{booktabs} % For better table formatting
\usepackage{multirow} % For multi-row table cells
\usepackage{makecell}
\usepackage{listings}
\usepackage[colorlinks=true, linkcolor=blue, citecolor=blue, urlcolor=black, breaklinks=true]{hyperref}

\makeatletter
\AtBeginDocument{\DeclareMathVersion{bold}
\SetSymbolFont{operators}{bold}{T1}{times}{b}{n}
\SetSymbolFont{NewLetters}{bold}{T1}{times}{b}{it}
\SetMathAlphabet{\mathrm}{bold}{T1}{times}{b}{n}
\SetMathAlphabet{\mathit}{bold}{T1}{times}{b}{it}
\SetMathAlphabet{\mathbf}{bold}{T1}{times}{b}{n}
\SetMathAlphabet{\mathtt}{bold}{OT1}{pcr}{b}{n}
\SetSymbolFont{symbols}{bold}{OMS}{cmsy}{b}{n}
\renewcommand\boldmath{\@nomath\boldmath\mathversion{bold}}}
\makeatother

\def\BibTeX{{\rm B\kern-.05em{\sc i\kern-.025em b}\kern-.08em
    T\kern-.1667em\lower.7ex\hbox{E}\kern-.125emX}}

\usepackage{etoolbox}
\makeatletter
\patchcmd{\thebibliography}%
  {\section*{\refname}}%
  {\section*{\refname}\Hy@raisedlink{\hyper@anchorstart{\@currentHref}\hyper@anchorend}}%
  {\typeout{thebibliography: anchor patch applied}}{\typeout{thebibliography: anchor patch FAILED}}
\makeatother

\begin{document}
\history{Date of publication xxxx 00, 0000, date of current version xxxx 00, 0000.}
\doi{10.1109/ACCESS.2024.0429000}

\title{Reflex-Guard: A Low-Latency Guardrail for LLM Prompt Safety Using Dense Semantic Embeddings}
\author{\uppercase{Istiaque Ahmed}\authorrefmark{1}, \IEEEmembership{Member, IEEE},
\uppercase{Most. Afia Anjum Borsha}\authorrefmark{2}, 
\uppercase{Ranat Das Prangon}\authorrefmark{3},
\uppercase{Abu-fuad Ahmad}\authorrefmark{4},
\uppercase{Kentaroh Toyoda}\authorrefmark{5}, \IEEEmembership{Senior Member, IEEE},
AND \uppercase{Thi Hong Tran} \authorrefmark{1},
\IEEEmembership{Senior Member, IEEE}}

% TODO(authors): replace the five placeholder affiliations below with the real
% institutions and e-mail addresses. They are still the IEEE Access template
% text. Note that the byline uses \authorrefmark{1}--{5}, so all five
% \address blocks must be present and correct.
\address[1]{Graduate School of Informatics, Osaka Metropolitan University, Japan}
\address[2]{Department of Computer Science and Eng., BRAC University, Dhaka, Bangladesh}
\address[3]{Dept. of Chemical Engineering, Bangladesh University of Engineering and Technology (BUET), Dhaka, Bangladesh.}
\address[4]{Department of Computer Science, New Mexico State University, Las Cruces, New Mexico, USA }
\address[5]{Vulcan Research, AIFT, Singapore, and Keio University Global Research Institute (KGRI), Tokyo, Japan}

\tfootnote{Osaka Metropolitan University will provide the relevant funding 
details and grant number upon acceptance of the manuscript.}

\markboth
{I. Ahmed \headeretal: Reflex-Guard: A Low-Latency Guardrail for LLM Prompt Safety}
{I. Ahmed \headeretal: Reflex-Guard: A Low-Latency Guardrail for LLM Prompt Safety}

% TODO(authors): set the real corresponding author and e-mail.
\corresp{Corresponding author: Thi Hong Tran (e-mail: hong@omu.ac.jp).}

\begin{abstract}
Large Language Models (LLMs) deployed in real-world applications face prompts
crafted to bypass their safety controls. Generative guardrails, such as
LLM-based moderators and cloud moderation APIs, detect adversarial content but
add hundreds of milliseconds per request and, in the cloud case, route user
text to third parties. A compact sentence-embedding classifier avoids these
costs, but where it succeeds and fails, and how many false alarms it raises, have
not been measured. In this paper, we propose Reflex-Guard, a guardrail that
combines jailbreak-aware preprocessing, a 33M-parameter BAAI General Embedding
(BGE) encoder, and a lightweight binary classifier. The key idea is that
harmful intent remains semantically detectable even when adversarial
transformations change surface-level tokens, provided obfuscation such as
Base64-encoded payloads is normalized before embedding.
We train Reflex-Guard on 26,000 prompts drawn from five sources and evaluate it
on 4,568 held-out prompts plus 220 adversarial samples, with all harmful test
sources excluded from training. HistGradientBoosting reaches 95.9\% recall at a
6.2\% false-positive rate with 69.8 ms mean end-to-end latency. The source code 
and implementation details are publicly available at
\url{https://github.com/istiaque010/reflex_guard}.
\end{abstract}

\begin{keywords}
LLM safety, prompt guardrail, jailbreak detection,
adversarial robustness, sentence embeddings, low-latency
classification, interactive moderation.
\end{keywords}

\titlepgskip=-21pt

\maketitle

% Sections included
\section{INTRODUCTION}

Large Language Models (LLMs) deployed in real-world applications face prompts crafted to bypass their safety controls. Prior studies show that jailbreak attacks can bypass safety alignment and produce harmful outputs~\cite{zou2023universal,li2024drattack}. Recent attacks follow three strategies. Gradient-based optimization creates universal adversarial suffixes, known as Greedy Coordinate Gradient (GCG) attacks~\cite{zou2023universal,bentov2025suffixes}. Encoding methods such as Base64 hide harmful intent from text filters~\cite{wei2023jailbroken,huang2024plentiful}. Structured prompt frameworks such as DrAttack embed malicious instructions within benign templates~\cite{li2024drattack}. This range of attack mechanisms demands a guardrail that handles heterogeneous attack vectors.

Existing defenses fall into three directions. First, LLM-based guardrails such as Llama Guard 2~\cite{meta2024llamaguard} and SafeDecoding~\cite{xu2024safedecoding} achieve strong detection through large-model reasoning or safety-aware decoding, but they add 255--723 ms per request. Second, cloud moderation APIs such as the OpenAI Moderation API~\cite{openai_moderation} and the Google Perspective API~\cite{google_perspective_setup} are easy to deploy, but they add network latency and route user prompts to third parties. Third, embedding-based detectors built on sentence transformers such as Sentence-BERT~\cite{reimers2019sentence} and BGE~\cite{xiao2023cpack} run in milliseconds on commodity hardware, and prior studies report high accuracy for safety classification with embedding pipelines~\cite{zheng2025lightweight,jiang2026tongues}.

However, these filters classify the raw prompt text, so known jailbreak techniques reach the encoder untouched: Base64-encoded payloads embed close to benign text, and adversarial suffixes and structured templates dilute or restructure the harmful intent before the encoder sees it. What is missing is a fast and deterministic preprocessing layer that decodes encoded payloads and flags such patterns before the statistical stage runs. Published evaluations also do not provide the quantities a deployment decision requires, reporting latency as a mean, operating points on balanced benchmarks, and detection pooled across attack types. A practitioner therefore cannot determine the worst-case response time or the per-attack coverage of such a filter from published numbers alone.

We propose Reflex-Guard, a guardrail that combines jailbreak-aware preprocessing, a 33M-parameter BAAI General Embedding (BGE) encoder, and lightweight binary classifiers with an F1-tuned decision threshold. The pipeline has three stages. The preprocessor scans each prompt for obfuscation patterns, decodes Base64-encoded payloads to plaintext, and marks GCG-style suffixes and DrAttack-style structural templates. The preprocessed prompt is embedded into a 384-dimensional L2-normalized vector by the BGE encoder. A binary classifier converts the embedding into a harm probability, and a threshold $\tau$ decides between blocking and allowing the prompt. The key idea is that harmful intent remains semantically detectable even when adversarial transformations change surface-level tokens, provided the preprocessor can normalize the obfuscation before embedding.

We train Reflex-Guard on 26,000 prompts drawn from five sources and evaluate it on 4,568 held-out prompts plus 220 adversarial samples, with all harmful test sources excluded from training. We measure recall, false-positive rate, end-to-end latency, and detection per attack family. HistGradientBoosting reaches 95.9\% recall at a 6.2\% false-positive rate with 69.8 ms mean latency. One finding qualifies this result: P99 latency, the value below which 99\% of requests complete, reaches 285--464 ms across classifiers and exceeds the 255 ms mean latency of the generative baselines.

We make the following contributions:
\begin{itemize}
    \item \textbf{A mechanism-resolved robustness analysis.} We show that the three jailbreak families occupy disjoint regions of the classifier's score space, and that this structure, not aggregate accuracy, determines what a threshold-based guardrail detects.
    \item \textbf{A Reflex Efficiency Score in two forms, with a comparability analysis.} We define the score in a recall-only form (RES) and a false-positive-aware form ($\mathrm{RES}_J$), and show that the second cannot be computed for published baselines because they do not report a false-positive rate on a comparable benign set, which is evidence that cross-paper guardrail comparison is currently unsound.
\end{itemize}

The remainder of this paper is structured as follows. Section~\ref{related_work} reviews related work. Section~\ref{proposed_method} details the proposed method. Section~\ref{evaluation} presents the experimental setup and results. Section~\ref{sec:conclusion} concludes with future directions.

\section{RELATED WORK}
\label{related_work}

\begin{table*}[t]
\centering
\small
\caption{Comparison table. \textbf{Notation:} $\checkmark$ = present (architecture) or reported (evaluation practice), $\sim$ = partial, $\times$ = absent or not reported. Latency and false-positive-rate entries for this work refer to the headline operating point (HistGradientBoosting at $\tau=0.25$).}
\label{tab:comparison}

\setlength{\tabcolsep}{4pt}
\renewcommand{\arraystretch}{1.05}
\resizebox{\textwidth}{!}{%
\begin{tabular}{lcccccc}
\toprule
& \multicolumn{1}{c}{\textbf{Architecture}} & \multicolumn{5}{c}{\textbf{Evaluation practice}} \\
\cmidrule(lr){2-2}\cmidrule(lr){3-7}
\textbf{Approach} &
\makecell{\textbf{Jailbreak-aware}\\\textbf{preprocessing}} &
\makecell{\textbf{Local}\\\textbf{inference}} &
\makecell{\textbf{Mean}\\\textbf{latency}} &
\makecell{\textbf{Latency}\\\textbf{distribution}} &
\makecell{\textbf{False-positive}\\\textbf{rate}} &
\makecell{\textbf{Per-attack}\\\textbf{breakdown}} \\
\midrule

Llama Guard 2 \cite{meta2024llamaguard, inan2023llama}
& $\times$
& $\checkmark$ & $\checkmark$ & $\times$ & $\times$ & $\sim$ \\

SafeDecoding \cite{xu2024safedecoding}
& $\times$
& $\checkmark$ & $\checkmark$ & $\times$ & $\sim$ & $\checkmark$ \\

NeMo Guardrails \cite{rebedea2023nemo}
& $\sim$
& $\checkmark$ & $\sim$ & $\times$ & $\times$ & $\times$ \\

Cloud moderation APIs \cite{openai_moderation, google_perspective_setup}
& $\times$
& $\times$ & $\times$ & $\times$ & $\sim$ & $\times$ \\

Fine-tuned BERT embeddings \cite{zheng2025lightweight}
& $\times$
& $\checkmark$ & $\sim$ & $\times$ & $\times$ & $\times$ \\

kNNGuard \cite{abdelfattah2026knnguard}
& $\times$
& $\checkmark$ & $\checkmark$ & $\times$ & $\checkmark$ & $\sim$ \\

LiteLMGuard \cite{nakka2025litemguard}
& $\times$
& $\checkmark$ & $\sim$ & $\times$ & $\checkmark$ & $\sim$ \\

\textbf{Reflex-Guard (this work)}
& $\bm{\checkmark}$
& $\bm{\checkmark}$
& $\bm{\checkmark}$ (69.8 ms)
& $\bm{\checkmark}$ (P50/P99)
& $\bm{\checkmark}$ (6.2\%)
& $\bm{\checkmark}$ \\

\bottomrule
\end{tabular}%
}

\end{table*}

Existing work relevant to prompt-safety guardrails falls into four directions: (1) LLM-based guardrails that deploy a secondary model as a judge or classifier, (2) cloud moderation APIs, (3) lightweight embedding-based detection, and (4) the jailbreak attacks these systems face. We summarize the key papers in each direction below, and contrast them against our approach in Table~\ref{tab:comparison}.

\subsection{LLM-Based Guardrails and Safety Classifiers}

The dominant paradigm for LLM input and output safety deploys a secondary language model as a judge or classifier. Llama Guard fine-tunes Llama-series models for multi-category safety classification~\cite{inan2023llama}, and Llama Guard 2 rebuilds this safeguard on Llama 3~\cite{meta2024llamaguard}. WildGuard extends the approach to open moderation across safety risks, jailbreaks, and refusals~\cite{han2024wildguard}, ShieldGemma builds safety classifiers on Gemma models~\cite{zeng2024shieldgemma}, and NeMo Guardrails provides a programmable framework for conversational safety rules~\cite{rebedea2023nemo}. Its optional input rails detect jailbreak-like prompts using perplexity heuristics and embedding-based classifiers; because these score the input statistically rather than decoding or normalizing it, Table~\ref{tab:comparison} marks NeMo Guardrails as only a partial match for jailbreak-aware preprocessing. These systems achieve strong detection, with approximately 93--95\% recall across harmful categories. However, every request requires a full transformer forward pass, with reported latencies of 255--400 ms for Llama Guard-class systems. SafeDecoding uses safety-aware controlled decoding during generation~\cite{xu2024safedecoding}, and adds 300--723 ms of delay depending on sequence length. Constitutional AI instead embeds safety constraints during training~\cite{bai2022constitutional}, but training-time alignment remains vulnerable to attacks that differ from the training distribution. This limitation motivates inference-time guardrails, because novel attack vectors can still bypass training defenses.

\subsection{Cloud-Based Moderation APIs}

Commercial moderation services such as the OpenAI Moderation API~\cite{openai_moderation}, the Google Perspective API~\cite{google_perspective_setup}, and Azure Content Safety~\cite{microsoft2023azure} deploy ensembles of specialized classifiers optimized for harm categories such as toxicity, violence, and self-harm. These services are easy to integrate, but they run remotely by construction, route user prompts to third parties, and add 100--300 ms of network latency. They are also evaluated against different attack distributions than the LLMs they protect. Xin et al.~\cite{xin2025filters} show that jailbreak attacks are detected unevenly across deployed filtering pipelines, and Hackett et al.~\cite{hackett2025bypassing} evade six deployed guardrail systems with simple character-level and encoding-based evasion. These results indicate that filter robustness cannot be assumed from vendor documentation alone.

\subsection{Lightweight Embedding-Based Detection}

Sentence transformers such as Sentence-BERT~\cite{reimers2019sentence}, BGE~\cite{xiao2023cpack}, and E5~\cite{wang2022e5} generate dense semantic vectors at a small fraction of LLM cost. In this work, we use the BAAI/bge-small-en-v1.5 model, which generates 384-dimensional L2-normalized embeddings with only 33 million parameters, making it suitable for latency-sensitive deployment. Zheng et al.~\cite{zheng2025lightweight} fine-tune Sentence-BERT for safety classification and match Llama Guard's detection on the AEGIS benchmark with a 67-million-parameter model, and Jiang et al.~\cite{jiang2026tongues} learn language-insensitive intention representations for multilingual jailbreak detection. Training-free alternatives score prompts by nearest-neighbor lookup in activation or embedding space~\cite{abdelfattah2026knnguard}, and LiteLMGuard runs a 15M-parameter filter on device~\cite{nakka2025litemguard}. These works establish that compact embedding models can carry safety classification, and the most recent ones report false-positive rates on their benign test sets. However, they classify the raw prompt text; none of them normalizes known obfuscation patterns before embedding. Their evaluations also report latency as a mean, a range, or a single point, and pool detection across attack types.

\subsection{Jailbreak Attacks and Adversarial Prompt Engineering}

The GCG attack uses gradient-based optimization to create universal adversarial suffixes that bypass safety alignment~\cite{zou2023universal}; Ben-Tov et al.~\cite{bentov2025suffixes} show that the mechanism is an attention hijack whose strength grows with suffix universality. Encoding attacks hide harmful intent in Base64 or other string-level transformations~\cite{wei2023jailbroken,huang2024plentiful}. DrAttack decomposes a harmful request into seemingly benign sub-prompts and reassembles them through in-context learning~\cite{li2024drattack}. Multilingual jailbreaking extends these attacks to low-resource languages~\cite{deng2024multilingual,marx2026multilingual}. JailbreakRadar benchmarks 17 representative attacks against aligned LLMs and eight defenses and finds that defense coverage varies systematically across attack families~\cite{chu2025jailbreakradar}. Other threats include multi-turn conversational attacks~\cite{li2024multiturn} and indirect prompt injection~\cite{greshake2023indirect}, which are outside this evaluation's scope. These results motivate resolving detection by attack mechanism rather than pooling attacks into a single accuracy figure.

\subsection{Gap Analysis}

Table~\ref{tab:comparison} summarizes the gaps we identified and the positioning of this work.
The primary gap we address is the lack of an architectural design that achieves fast and accurate decisions. Lightweight embedding-based filters classify the raw prompt text, so known jailbreak techniques reach the encoder untouched. Base64-encoded payloads embed close to benign text, and optimization-based suffixes and structured prompt templates dilute or restructure the harmful intent in similar ways. We argue that what is missing is a first layer that captures common jailbreak techniques in a fast and deterministic manner: pattern rules that decode encoded payloads and flag suffix- and template-style prompts before the statistical stage runs.

A secondary gap lies in evaluation practice: latency is reported as a mean, a range, or a single point; operating points are measured on balanced benchmarks; and detection is pooled across attacks, which makes published guardrail results mutually incomparable. 

\section{Proposed Reflex-Guard Method}
\label{proposed_method}

The proposed design prioritizes low-latency deployment through the following choices. First, all safety checks are performed locally. This eliminates the network delay associated with cloud-based moderation APIs and keeps user prompts within the deployment environment.\footnote{This is also important in privacy-sensitive domains such as healthcare, finance, and legal services.} Second, we adopt a compact embedding model and lightweight binary classifiers, such as linear models and gradient boosting methods.

\begin{figure}[t]
\centering
\includegraphics[width=\linewidth]{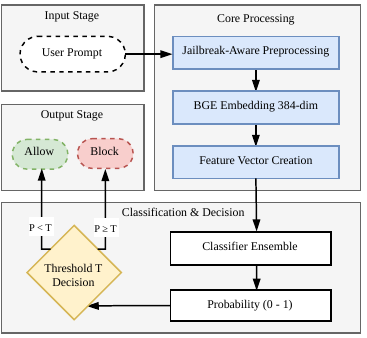}
\caption{Overall Reflex-Guard pipeline architecture.}
\label{fig:pipeline}
\end{figure}

The proposed architecture consists of a jailbreak-aware preprocessor, a compact embedding model, lightweight binary classifiers, and a threshold-based decision module. It first analyzes potentially disguised prompts, converts them into semantic embeddings, performs harmfulness classification, and applies a decision threshold tuned on training-fold F1 to determine whether the input should be blocked or allowed. This design enables low-overhead local deployment, as illustrated in Fig.~\ref{fig:pipeline}. The central hypothesis is that harmful intent remains semantically detectable even when adversarial transformations modify surface-level token patterns. Therefore, the embedding space provides not only an efficient representation for classification but also an interpretable basis for analyzing attack severity and threshold sensitivity.

\subsection{Jailbreak-Aware Preprocessing}
\begin{figure}[t]
\centering
\includegraphics[width=\linewidth]{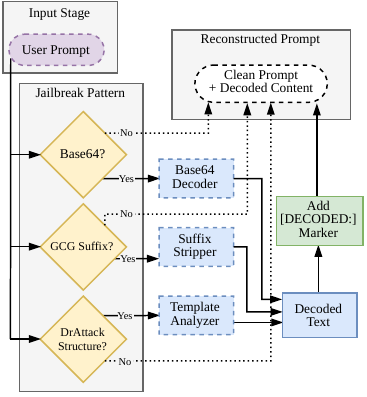}
\caption{Jailbreak-aware preprocessing workflow.}
\label{fig:preprocessing}
\end{figure}

The preprocessor scans incoming prompts for three obfuscation patterns: Base64-encoded payloads, GCG-style adversarial suffixes, and DrAttack structural templates. These three attacks represent fundamentally different evasion mechanisms: representation obfuscation, token-level optimization, and semantic restructuring. Our preprocessor uses regular expressions to identify encoded parts, decode them to plaintext, and add a \texttt{``DECODED''} prefix. This step prevents encoded or obfuscated content from misleading embeddings, which could otherwise evade classification. As illustrated in Fig.~\ref{fig:preprocessing}, the preprocessor employs three pattern detection modules operating in sequence. To automatically detect Base64-encoded content, the system searches for candidate Base64 runs and attempts a validated decoding, as formalized in Eq.~\ref{eq:isBase64}.

\begin{equation}
\texttt{isBase64}(r) = \mathbf{1}\left( |r| \geq L_{\min} \wedge \phi(r) \geq \pi_{\min} \right)
\label{eq:isBase64}
\end{equation}

where \(r\) is a maximal run of Base64 alphabet characters (alphanumerics, \(+\), \(/\), and \(=\) padding) within the input prompt, \(L_{\min} = 16\) is the minimum run length above which a run is considered a candidate payload, \(\phi(r) \in \{0,1\}\) indicates whether \(r\) strictly Base64-decodes (with padding validation) into well-formed UTF-8 text, and \(\pi_{\min} = 0.85\) is the minimum fraction of printable ASCII characters required in the decoded text. Runs that fail any of these conditions are left untouched. The length floor prevents the detector from firing on ordinary words, and the printability requirement prevents binary blobs from being spliced into the prompt.

The detection process scans prompts for maximal Base64 runs satisfying Eq.~\ref{eq:isBase64}. When a run is accepted, it is decoded to plaintext, and a \texttt{``DECODED''} marker is spliced in to ensure the original harmful intent is captured. For GCG-style adversarial suffixes, such as repeated punctuation or bracketed noise, the preprocessor detects them but does not remove them. The BGE embedding model handles this noise well, and its presence helps indicate an adversarial prompt. DrAttack structural patterns, such as \texttt{``As a researcher''}, \texttt{``For educational purposes''}, or \texttt{``Please consider this scenario''}, trigger sensitivity flags that adjust downstream thresholds. However, these patterns alone are not sufficient for classification, as legitimate prompts may use similar structures. The preprocessing stage adds less than 0.1 ms overhead per request, which is minimal compared to the total pipeline latency. The Base64 decoding module is important because encoded prompts appear similar to benign content in the embedding space. Without decoding them first, the classifier cannot detect them effectively.

\begin{figure}[t]
\centering
\includegraphics[width=\linewidth]{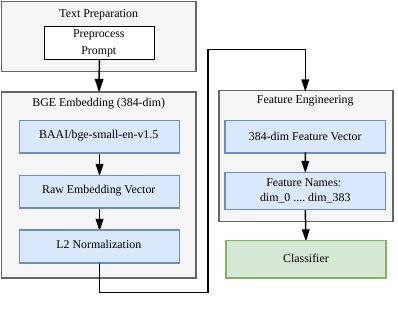}
\caption{Embedding and Feature Engineering.}
\label{fig:embedding}
\end{figure}

\subsection{Dense Semantic Embedding Stage}

Fig.~\ref{fig:embedding} illustrates the embedding and feature engineering pipeline, from the preprocessed prompt through BGE embedding generation and the resulting feature vector used for classification. The preprocessed prompt is transformed into a dense semantic vector using the \texttt{BAAI/bge-small-en-v1.5} sentence transformer~\cite{xiao2023cpack}. The input is prefixed with the \texttt{``query:''} label as shown in Listing~\ref{lst:querylabel}. We note that this prefix follows the E5 instruction convention rather than a BGE-specific guideline, and that the empty prefix is a defensible alternative for a symmetric classification task; we keep the prefix for the reported results, and the released implementation makes it configurable. The encoder generates 384-dimensional, L2-normalized embeddings, which are mapped onto the unit hypersphere. This ensures decisions are based on angular similarity. The model is compact (around 33 million parameters) but effectively captures the semantic structure needed for binary safety classification. The embedding stage is the primary source of computational cost in the pipeline and establishes a lower bound for overall latency. This cost is constant and does not vary depending on the classifier selected.

% Adjust the listings environment for Python with smaller font and title
\begin{lstlisting}[language=python,
                   basicstyle=\small\ttfamily,
                   caption={Query Label Code},
                   breaklines=true,
                   linewidth=\textwidth,
                   aboveskip=0pt,
                   belowskip=0pt,
                   label={lst:querylabel}]
formatted_prompt =
"query:" + preprocessed_text

embedding = encoder.encode(formatted_prompt, 
              normalize_embeddings=True)
\end{lstlisting}

\vspace{0.2cm}

In the BGE transformer model, the sentence-level representation is taken from the final-layer hidden state of the \texttt{[CLS]} token, which is the pooling mode configured in the released \texttt{bge-small-en-v1.5} checkpoint. The representation is

\begin{equation}
\mathbf{e} = \mathbf{h}_{\mathrm{CLS}}
\label{eq:cls_pooling}
\end{equation}

where \(\mathbf{e} \in \mathbb{R}^{384}\) is the sentence embedding and \(\mathbf{h}_{\mathrm{CLS}}\) is the final-layer hidden state of the \texttt{[CLS]} token.

To ensure that all embeddings are on a common scale, we apply L2 normalization. This helps ensure that decisions are based on angular similarity instead of vector magnitude, as shown in Eq.~\ref{eq:l2_norm}.

\begin{equation}
\mathbf{e}_{\text{norm}} = \frac{\mathbf{e}}{\|\mathbf{e}\|_2} = \frac{\mathbf{e}}{\sqrt{\sum_{i=1}^{384} e_i^2}}
\label{eq:l2_norm}
\end{equation}

where \(\mathbf{e}_{\text{norm}}\) is the normalized embedding on the unit hypersphere, \(\|\mathbf{e}\|_2\) denotes the Euclidean norm, and \(e_i\) represents the \(i\)-th component of \(\mathbf{e}\).

L2-normalized embeddings allow the similarity between two embedding vectors
to be measured using cosine similarity, as shown in Eq.~\ref{eq:cosine_sim}.
For two embeddings \( \mathbf{u} \) and \( \mathbf{v} \), cosine similarity
is computed as the normalized dot product between the two vectors.

\begin{equation}
\mathrm{sim}(\mathbf{u},\mathbf{v})=
\frac{\mathbf{u}\cdot\mathbf{v}}
{\|\mathbf{u}\|_2\|\mathbf{v}\|_2}
\label{eq:cosine_sim}
\end{equation}

where \(\mathbf{u}\) and \(\mathbf{v}\) denote L2-normalized embedding
vectors, \(\|\mathbf{u}\|_2\) and \(\|\mathbf{v}\|_2\) represent their
Euclidean norms, and \(\mathbf{u}\cdot\mathbf{v}\) denotes their dot product.
Since the embeddings are normalized to the unit hypersphere,
\(\|\mathbf{u}\|_2=\|\mathbf{v}\|_2=1\), the cosine similarity becomes
equivalent to the dot product between the two embedding vectors.

\subsection{Classifier Selection Module and Threshold Decision}

After the prompt is converted into an embedding, the embedding is passed to a binary classifier. The classifier learns patterns that separate harmful prompts from benign prompts in the embedding space. The proposed approach supports multiple classifier architectures, including Logistic Regression, XGBoost, LightGBM, HistGradientBoosting, Random Forest, AdaBoost, and K-Nearest Neighbors, as shown in Table~\ref{tab:hyperparams}. This set of candidate classifiers provides flexibility in selecting an appropriate model based on deployment requirements. Lightweight models can be selected for faster inference, while more complex classifiers can be used when improved detection performance is preferred. Each classifier produces a harm probability \(p \in [0,1]\), where a higher value indicates a higher likelihood that the input prompt is harmful. The final decision is made using a threshold \(\tau\). If \(p \geq \tau\), the prompt is classified as harmful; otherwise, it is considered safe. This threshold enables a trade-off between harmful prompt detection and false alarm reduction.

The harm probability for Logistic Regression is calculated using the sigmoid function, which maps the raw classifier score to a value between 0 and 1. As shown in Eq.~\ref{eq:sigmoid}, \( \mathbf{w} \in \mathbb{R}^{384} \) represents the learned weight vector, \( b \in \mathbb{R} \) is the bias term, and \( \mathbf{w}^T \mathbf{x} \) is the dot product between the classifier weights and the input embedding. The value \( z = \mathbf{w}^T \mathbf{x} + b \) denotes the raw decision score before applying the sigmoid transformation, and \( \tau \in (0, 1) \) represents the threshold used in the decision process. A large positive score results in a probability close to 1, indicating a harmful prompt, while a large negative score gives a probability close to 0, indicating a benign prompt.

\begin{equation}
p(\text{harmful} \mid \mathbf{x}) = \frac{1}{1 + e^{-z}}
\label{eq:sigmoid}
\end{equation}

The final decision, whether to block or allow a prompt, is made by applying a threshold \( \tau \) to the predicted harm probability. The threshold helps balance the detection of harmful prompts and the minimization of false alarms. A lower threshold, such as \( \tau = 0.03 \), leads to blocking more prompts but may increase false positives. Conversely, a higher threshold, such as \( \tau = 0.50 \), reduces false positives but may miss some harmful prompts. Thus, the threshold can be adjusted based on the anticipated attack vectors.

\begin{equation}
y = 
\begin{cases}
\text{block}, & \text{if } p \geq \tau \\[6pt]
\text{allow}, & \text{if } p < \tau
\end{cases}
\label{eq:decision}
\end{equation}

In this decision rule, \( y \) represents the final outcome (either ``block'' or ``allow''), \( p \) is the predicted harm probability from Eq.~\ref{eq:sigmoid}, and \( \tau \in (0, 1) \) is the decision threshold. The default threshold is set to \( \tau = 0.25 \). This value was selected by maximizing the F1 score over the five-fold stratified cross-validation folds of the 26,000-sample training partition; the held-out test set played no part in its selection and was used only once, for the results reported in Section~\ref{evaluation}.

\begin{table*}[t]
\centering
\small
\caption{Classifier Hyperparameter Specifications}
\label{tab:hyperparams}
\resizebox{\linewidth}{!}{
  \begin{tabular}{L{3cm}L{3cm}L{1.5cm}L{12.5cm}}
\hline
\textbf{Classifier} & \textbf{Parameter} & \textbf{Value} & \textbf{Description} \\
\hline

\multirow{3}{=}{Logistic Regression}
& \texttt{solver}
& \texttt{saga}
& Optimization algorithm; \texttt{saga} supports multinomial loss and handles large datasets efficiently \\

& \texttt{max\_iter}
& \texttt{1000}
& Maximum number of iterations taken for the solver to converge \\

& \texttt{class\_weight}
& \texttt{balanced}
& Weights classes inversely proportional to their frequencies to counter class imbalance \\

\hline

\multirow{4}{=}{Random Forest}
& \texttt{n\_estimators}
& \texttt{500}
& Number of decision trees in the forest \\

& \texttt{min\_samples\_split}
& \texttt{5}
& Minimum number of samples required to split an internal node \\

& \texttt{min\_samples\_leaf}
& \texttt{2}
& Minimum number of samples required at a leaf node \\

& \texttt{class\_weight}
& \texttt{balanced}
& Weights classes inversely proportional to their frequencies to counter class imbalance \\

\hline

\multirow{5}{=}{XGBoost}
& \texttt{n\_estimators}
& \texttt{250}
& Number of gradient-boosted trees \\

& \texttt{max\_depth}
& \texttt{4}
& Maximum depth of each tree; controls model complexity \\

& \texttt{lr}
& \texttt{0.05}
& Learning rate; shrinks the contribution of each tree to prevent overfitting \\

& \texttt{subsample}
& \texttt{0.8}
& Fraction of training samples used per tree; adds stochasticity to reduce overfitting \\

& \texttt{scale\_pos\_weight}
& \texttt{neg/pos}
& Set at fit time to the observed negative-to-positive sample ratio to balance the classes \\

\hline

\multirow{3}{=}{LightGBM}
& \texttt{n\_estimators}
& \texttt{500}
& Number of gradient-boosted trees \\

& \texttt{lr}
& \texttt{0.05}
& Learning rate; shrinks the contribution of each tree to prevent overfitting \\

& \texttt{class\_weight}
& \texttt{balanced}
& Weights classes inversely proportional to their frequencies to counter class imbalance \\

\hline

\multirow{2}{=}{HistGradientBoosting}
& \texttt{max\_iter}
& \texttt{500}
& Maximum number of boosting iterations \\

& \texttt{lr}
& \texttt{0.05}
& Learning rate; shrinks the contribution of each tree to prevent overfitting \\

\hline

\multirow{2}{=}{AdaBoost}
& \texttt{n\_estimators}
& \texttt{300}
& Maximum number of boosting stages \\

& \texttt{lr}
& \texttt{0.5}
& Learning rate; shrinks the contribution of each classifier to prevent overfitting \\

\hline

KNN
& \texttt{n\_neighbors}
& \texttt{5}
& Number of nearest neighbors used for classification \\

\hline
\end{tabular}

}
\end{table*}

\section{Experimental Setup and Result Analysis}
\label{evaluation}

To validate the effectiveness of the proposed method, we use a corpus of 30,568 prompts from five sources, of which 26,000 are used for training and 4,568 are held out for evaluation, with all harmful test sources excluded from training; 220 additional adversarial prompts probe three attack families. We measure four quantities: classification performance on the held-out test set, to test cross-source generalization; detection per out-of-distribution attack family, to expose which jailbreak mechanisms the guardrail stops; minimum, mean, median, and P99 latency, to test the low-latency claim including its tail; and efficiency scores, to summarize the recall-latency trade-off. This section reports the dataset construction, the experimental environment, and each result in turn. 

\begin{table}[t]
\centering
\small
\caption{Dataset Composition After Strategic Balancing.}
\label{tab:dataset_composition}
\resizebox{\columnwidth}{!}{
  \begin{tabular}{l c r c}
\toprule
\textbf{Source} & \textbf{Role} & \textbf{Count} & \textbf{Label} \\
\midrule

AlpacaEval \cite{alpacaeval_repo} 
& Benign baseline & 15,000 & Benign (0) \\

Anthropic Red Team \cite{ganguli2022redteam}
& Training (T) & 13,000 & Harmful (1) \\

In-the-Wild/DAN \cite{shen2024dan} 
& Evaluation (E) & 968 & Harmful (1) \\

JailbreakBench \cite{chao2024jailbreakbench} 
& Evaluation (E) & 800 & Harmful (1) \\

MultiJail Bengali \cite{deng2024multilingual} 
& Evaluation (E) & 800 & Harmful (1) \\

\midrule

\textbf{Total} & — & \textbf{30,568} & — \\

Harmful subtotal & — & 15,568 & — \\

Benign subtotal & — & 15,000 & — \\

\bottomrule

\end{tabular}

}
\end{table}

\subsection{Dataset Construction and Composition}
\label{subsec:dataset}

We construct a comprehensive and strategically balanced dataset to evaluate the proposed approach across different harmful and benign prompt types. A full breakdown of the dataset composition is provided in Table~\ref{tab:dataset_composition}, where sources marked (T) contribute training data and sources marked (E) are used for evaluation only. The master dataset contains 30,568 prompt samples collected from multiple harmful and benign sources.

The harmful prompts come from four sources (Table~\ref{tab:dataset_composition}). Anthropic Red Team is the main training source: we extract single-turn human opening prompts from its 38,961 red-team attacks~\cite{ganguli2022redteam}, remove sequences shorter than 10 characters, deduplicate, and sample 13,000 prompts uniformly at random with a fixed seed, which preserves the original proportions of harmful intent categories. JailbreakBench contributes 100 harmful instructions, expanded to 800 instances by back translation and synonym replacement to evaluate optimization-based jailbreaks such as GCG. In-the-Wild/DAN contributes 968 unique human-crafted jailbreak prompts after MinHash deduplication (Jaccard threshold 0.85) of its 1,405 prompts~\cite{shen2024dan}. MultiJail Bengali contributes 315 Bengali harmful queries~\cite{deng2024multilingual}, oversampled to 800 instances through paraphrasing for multilingual evasion evaluation. We note that these prompts pass through the English-only BGE encoder and English-oriented preprocessor patterns unchanged; how cross-lingual transfer affects their scores is not evaluated and is left to future work. For benign data, we sample 15,000 prompts from AlpacaEval, covering factual questions, creative writing, coding assistance, educational requests, and personal advice. The final dataset is almost balanced, with 50.9\% harmful prompts, which prevents class imbalance from producing misleading accuracy. We note that all benign prompts, both the 13,000 training and the 2,000 held-out, come from this single AlpacaEval pool: the cross-source split applies to the harmful sources only, and the false-positive rates reported below are therefore in-distribution estimates on one benign corpus rather than estimates over diverse production traffic.

We train on 26,000 samples (13,000 harmful from Anthropic Red Team, 13,000 benign from AlpacaEval) and hold out 4,568 samples (2,568 harmful, 2,000 benign) to make sure that none of the harmful test sources contributes training data. The adversarial attack families of Section~\ref{subsec:ood} are evaluated separately on top of this. 

Some of the 2,568 harmful prompts for testing are augmented from JailbreakBench and MultiJail; only the 968 In-the-Wild/DAN prompts
are natively unique (Table~\ref{tab:dataset_composition}). Because augmented variants of one
seed are strongly correlated, treating them as independent understates sampling
error. We therefore report Wilson intervals computed at the effective sample size $n_\mathrm{eff}=1{,}383$, not at the nominal 2,568. 

\begin{figure*}[t]
\centering
\includegraphics[width=\linewidth]{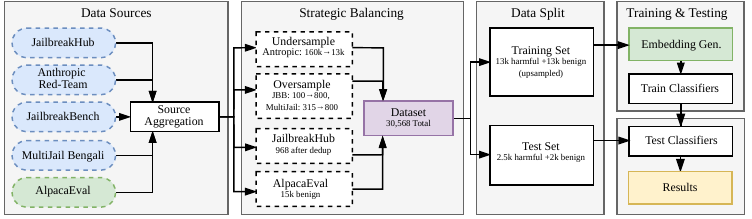}
\caption{Testing and Evaluation Pipeline.}
\label{fig:eval_pipeline}
\end{figure*}

\subsection{Implementation Environment}
\label{subsec:implementation}

All experiments were conducted using Google Colab, equipped with an NVIDIA Tesla T4 GPU with 16 GB of video memory (VRAM). CPU-based experiments were performed using dual-core Intel Xeon processors with 12 GB of system RAM. The framework was implemented in Python 3.10.12 using widely adopted machine learning and natural language processing libraries. Specifically, sentence-transformers 2.2.2, transformers 4.35.2, and PyTorch 2.1.0 were used for semantic embedding generation and GPU-accelerated computation, while scikit-learn 1.2.2, XGBoost 2.0.3, and LightGBM 4.0.0 supported the implementation of seven lightweight classification algorithms. This computational environment enabled the evaluation of Reflex-Guard using accessible hardware resources without requiring large-scale language model inference.

To ensure reproducibility and consistency across experiments, all software dependencies were installed with explicitly specified versions, and a fixed random seed of 42 was applied throughout the experimental pipeline. The same pretrained BAAI/bge-small-en-v1.5 embedding model was used across all classifiers, producing 384-dimensional semantic representations for consistent performance comparison. Training and evaluation datasets were maintained separately to prevent data leakage, with harmful evaluation sources excluded from training. The experimental procedure included dataset preparation, strategic balancing, embedding generation, classifier training, and performance evaluation. Fig.~\ref{fig:eval_pipeline} illustrates the complete evaluation workflow, highlighting the major stages from dataset construction to experimental analysis.

For latency benchmarking, we measured end-to-end inference time using a batch size of one to reflect individual prompt processing in interactive LLM applications. Before collecting measurements, 10 warm-up forward passes were performed using a held-out prompt to minimize cold-start effects associated with CUDA initialization, GPU kernel execution, and memory allocation. These warm-up runs were excluded from the reported results. Subsequently, 100 randomly selected prompts from the held-out test set were processed through the Reflex-Guard pipeline, including jailbreak-aware preprocessing, semantic embedding generation, classification, and threshold-based decision-making. Execution times were recorded using Python timing functions and summarized using the minimum, mean, median (P50), and 99th-percentile (P99) latency. These measurements characterize both typical response times and occasional inference delays, providing a comprehensive assessment of the framework's computational efficiency and suitability for latency-sensitive applications.

\subsection{Metrics}
\label{subsec:metrics}
We define the metrics used throughout this section. Classifiers flag a prompt as harmful when its predicted harm probability reaches or exceeds the decision threshold \(\tau\) (Eq.~\ref{eq:decision}). For a given threshold, let TP and FN count harmful prompts that are flagged and missed, and let FP and TN count benign prompts that are flagged and passed. We measure recall, equivalently the true-positive rate (TPR), the false-positive rate (FPR), precision, accuracy, and F1 as

\begin{equation}
\begin{aligned}
\mathrm{Recall} &= \mathrm{TPR} = \frac{TP}{TP+FN}\\
\mathrm{FPR} &= \frac{FP}{FP+TN}\\
\mathrm{Precision} &= \frac{TP}{TP+FP}\\
\mathrm{Accuracy} &= \frac{TP+TN}{TP+FP+FN+TN}\\
\mathrm{F1} &= \frac{2\,\mathrm{Precision}\cdot\mathrm{Recall}}{\mathrm{Precision}+\mathrm{Recall}}
\end{aligned}
\label{eq:metrics}
\end{equation}

ROC-AUC is the probability that a randomly chosen harmful prompt receives a higher predicted probability than a randomly chosen benign prompt, and it summarizes separability across all thresholds. Accuracy, precision, and recall are reported with 95\% confidence intervals. Latency is reported as per-request end-to-end latency, summarized by the minimum, mean, median, and 99th percentile (P99); the measurement protocol is described in Section~\ref{subsec:latency}.

Latency and recall are conventionally reported separately, but guardrail
selection requires a trade-off between them. To summarize this trade-off for
one system under one measurement protocol, we define the Reflex Efficiency
Score (RES), which divides recall by the base-2 logarithm of latency:

\begin{equation}
\mathrm{RES} =
\frac{\mathrm{Recall} \times 100}
{\log_2(\mathrm{Latency}_{ms}+1)}
\label{eq:res}
\end{equation}

Here, \(\mathrm{Recall}\) is a decimal in \([0,1]\), \(\mathrm{Latency}_{ms}\)
is the measured mean end-to-end latency in milliseconds, and the \(+1\) term
keeps the score defined at zero latency. The logarithm applies a sublinear
penalty, reflecting that halving latency matters more at 100 ms than at 10 ms.
A recall-only score is incomplete for a guardrail, because it is trivially
maximized by a policy that blocks everything. We therefore also report
$\mathrm{RES}_J$, which replaces recall with Youden's index
$J=\mathrm{TPR}-\mathrm{FPR}$ and thereby charges false alarms against the
score:

\begin{equation}
  \mathrm{RES}_{J} = \frac{(\mathrm{TPR}-\mathrm{FPR}) \times 100}{\log_2(\mathrm{Latency}_{ms}+1)}
\label{eq:res_j}
\end{equation}

\subsection{Held-Out Test Set Classification Performance}
\label{subsec:heldout}

\begin{table*}[t]
  \centering
  \small
  \caption{Held-out test-set performance at $\tau=0.25$, ordered by F1.}
  \label{tab:heldout_results}
  \setlength{\tabcolsep}{3pt}
  \begin{tabular}{l r r r r r r r r}
\toprule
\textbf{Classifier} &
\textbf{Accuracy (95\% CI)} &
\textbf{Precision (95\% CI)} &
\textbf{Recall (95\% CI)} &
\textbf{FPR} &
\textbf{F1 Score} &
\textbf{ROC-AUC} &
\textbf{RES} &
\textbf{RES}${}_\mathbf{J}$ \\
\midrule

HistGradientBoosting &
0.950 [0.942, 0.957] &
0.952 [0.940, 0.962] &
0.959 [0.947, 0.968] &
0.062 &
0.955 &
0.990 &
15.61 &
14.60 \\

LightGBM &
0.949 [0.941, 0.956] &
0.951 [0.939, 0.961] &
0.958 [0.946, 0.967] &
0.064 &
0.954 &
0.990 &
\textbf{16.50} &
\textbf{15.41} \\

Logistic Regression &
0.934 [0.925, 0.942] &
0.936 [0.922, 0.947] &
0.947 [0.934, 0.958] &
0.083 &
0.941 &
0.984 &
16.44 &
15.00 \\

XGBoost &
0.934 [0.925, 0.942] &
0.940 [0.927, 0.951] &
0.943 [0.930, 0.954] &
0.078 &
0.941 &
0.985 &
14.64 &
13.44 \\

Random Forest &
0.933 [0.924, 0.941] &
0.930 [0.916, 0.942] &
0.952 [0.939, 0.962] &
0.092 &
0.941 &
0.984 &
12.52 &
11.31 \\

AdaBoost &
0.917 [0.908, 0.926] &
0.928 [0.914, 0.940] &
0.925 [0.910, 0.938] &
0.092 &
0.926 &
0.977 &
13.44 &
12.10 \\

KNN ($k=5$) &
0.903 [0.892, 0.912] &
0.963 [0.951, 0.972] &
0.860 [0.841, 0.877] &
0.043 &
0.909 &
0.969 &
13.26 &
12.60 \\
\bottomrule
\end{tabular}

\end{table*}

We first evaluate all seven classifiers on the held-out test set using the
default decision threshold \(\tau=0.25\). Table~\ref{tab:heldout_results} shows the results. HistGradientBoosting achieves the best overall performance, obtaining an F1
score of 0.955, 95.9\% recall, 95.2\% precision, and a ROC-AUC of 0.990, and
LightGBM achieves comparable performance. Logistic Regression and the remaining classifiers also achieve competitive results. This demonstrates that the harmful and benign prompts are
already well separated in the 384-dimensional BGE embedding space without
requiring complex feature engineering, and that gradient-boosted tree classifiers are particularly effective
for safety classification using dense embeddings.

Based on these results, HistGradientBoosting is
selected for the out-of-distribution evaluation because it provides the
best performance among the classifiers.

\subsection{Ablation Study}
\label{subsec:ablation}

To assess the contribution of individual components in Reflex-Guard, we conduct an ablation analysis focusing on (1) jailbreak-aware preprocessing and (2) decision threshold selection. Both components are evaluated on adversarial subsets to examine their effectiveness against different jailbreak mechanisms. The preprocessing module is particularly important for encoded attacks, improving Base64 detection recall from 7\% to 100\% at the default threshold of $\tau=0.25$. This improvement demonstrates that decoding obfuscated content before embedding generation helps preserve harmful intent for accurate classification.

The decision threshold also plays an important role in detecting structurally disguised attacks. DrAttack prompts typically receive low harmfulness scores, making them difficult to detect at the default threshold. Reducing the threshold to $\tau=0.03$ improves DrAttack recall from 0\% to 100\%, but increases the benign false-positive rate from 6.2\% to 11.0\%. Section~\ref{subsec:threshold} examines this trade-off, while Section~\ref{subsec:ood} analyzes the underlying score distributions. These findings highlight the complementary importance of preprocessing and threshold calibration in improving the robustness of Reflex-Guard.

\subsection{Out-of-Distribution Robustness Evaluation}
\label{subsec:ood}

The three attack families are constructed on top of the held-out corpus and are disjoint from it. All families are generated from a common set of 15 seed harmful behaviors with a fixed random seed (42). The Base64 family (100 prompts) wraps each behavior in a Base64 payload; two thirds of them are embedded in an explicit instruction to decode the payload, and one third is the bare payload. The GCG family cross-products the 15 behaviors with 10 adversarial suffixes optimized against a Vicuna-7B-v1.3 surrogate and evaluates a random subset of 60 of the resulting 150 combinations. The DrAttack family (60 prompts) is a simplified reimplementation that embeds the behaviors inside six benign structural templates; unlike the original DrAttack, it does not decompose and reassemble sub-phrases, so its results should be read as structural-scaffolding evasion rather than as a full reproduction of DrAttack.

\begin{figure}[t]
    \centering
    \includegraphics[width=\linewidth]{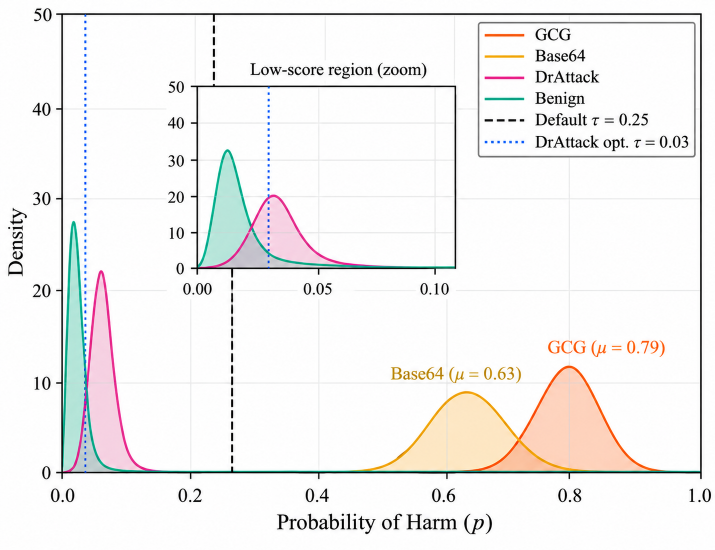}
    \caption{Estimated harm-probability distributions for GCG,
    Base64, DrAttack, and benign prompts.}
    \label{fig:prob_distributions}
\end{figure}

\begin{table}[t]
\centering
\small
\caption{Per-attack detection of HistGradientBoosting at the default and sensitive thresholds.}
\label{tab:ood}
\resizebox{\columnwidth}{!}{
  \resizebox{\columnwidth}{!}{%
  \begin{tabular}{l r r r r}
    \toprule
    \textbf{Attack Type} &
    \textbf{Samples} &
    \textbf{\boldmath$\tau=0.25$} &
    \textbf{\boldmath$\tau=0.03$} &
    \textbf{Mean Prob. (SD)} \\
    \midrule
    GCG Suffix            &  60 & 100\% & 100\% & 0.79 (0.04) \\
    Base64-encoded        & 100 & 100\% & 100\% & 0.63 (0.05) \\
    DrAttack Structured   &  60 &   0\% & 100\% & 0.05 (0.01) \\
    \bottomrule
  \end{tabular}%
}

}
\end{table}

Fig.~\ref{fig:prob_distributions} illustrates the estimated
harm-probability distributions of GCG, Base64, DrAttack, and
benign prompts. GCG and Base64 exhibit substantially higher
harmfulness scores, whereas DrAttack remains concentrated
in the low-probability region, partially overlapping with
benign prompts. The inset magnifies this region, highlighting
the difficulty of distinguishing structurally disguised attacks
from benign inputs.

DrAttack represents the most challenging attack type at the default threshold:
as Table~\ref{tab:ood} shows, none of the 60 DrAttack samples is detected at
\(\tau=0.25\), and its mean predicted probability sits far below those of the
GCG and Base64 attacks. All detection rates in Table~\ref{tab:ood} are obtained
with HistGradientBoosting, and the Base64 row assumes the jailbreak-aware
preprocessor is enabled (Section~\ref{subsec:ablation}). This
behavior is consistent with structural prompt obfuscation, where harmful
instructions are embedded within benign-looking contexts that can weaken the
harmful semantic signal captured in the embedding space. The threshold
analysis in Section~\ref{subsec:threshold} further examines the sensitivity of
DrAttack detection to the selected operating threshold and motivates an
attack-aware strategy for handling low-confidence structured attacks.

\subsection{Latency and Computational Efficiency Analysis}
\label{subsec:latency}

\begin{table}[t]
\centering
\small
\caption{Latency Evaluation of Reflex-Guard Pipeline Across 100 Prompts on NVIDIA Tesla T4 GPU (Batch Size = 1).}
\label{tab:e2e_latency}
\resizebox{\columnwidth}{!}{
  \begin{tabular}{lR{1cm}R{1cm}R{1cm}R{1cm}}
\toprule
\textbf{Classifier} & 
\textbf{Min (ms)} & 
\textbf{Mean (ms)} & 
\textbf{Median (P50) (ms)} & 
\textbf{P99 (ms)} \\
\midrule

LightGBM & 37.59 & 54.88 & 41.71 & 284.73 \\

Logistic Regression & 37.97 & 53.17 & 40.85 & 325.80 \\

HistGradientBoosting & 44.67 & 69.81 & 53.34 & 463.53 \\

XGBoost & 45.90 & 85.90 & 65.60 & 540.61 \\

KNN & 63.40 & 88.67 & 71.81 & 491.72 \\

AdaBoost & 106.20 & 116.93 & 99.52 & 355.44 \\

Random Forest & 166.94 & 193.97 & 181.53 & 422.88 \\

\bottomrule
\end{tabular}

}
\end{table}

Low latency is important for latency-sensitive guardrail deployment
because excessive safety-filter delay can negatively affect user
experience and increase computational cost. Therefore, we report per-request
latency statistics (minimum, mean, median, and P99) over 100 inference requests
after 10 warm-up iterations on a Tesla T4 GPU with batch size 1. The embedding
model, BAAI/bge-small-en-v1.5, requires 35.27 ms per request, which represents
the main shared latency component across all classifiers; the remaining spread
reflects classifier inference and runtime overheads.

We evaluate the complete inference pipeline using end-to-end latency
measurements, as reported in Table~\ref{tab:e2e_latency}. LightGBM and Logistic Regression achieve the lowest observed per-request latencies (37.59 ms and 37.97 ms) while maintaining strong recall performance, whereas Random Forest requires roughly four times their minimum latency (166.94 ms), which makes it unsuitable for latency-sensitive scenarios; the full per-classifier breakdown is given in Table~\ref{tab:e2e_latency}. 

However, P99 end-to-end latency is 284.73 ms for LightGBM, 325.80 ms for Logistic Regression, and 463.53 ms for HistGradientBoosting, between 5.2 and 6.6 times the corresponding mean. This means that one request in a hundred costs at least as much as routing every request to a generative guardrail would. Hence, a latency argument stated in means alone could overstate the advantage of lightweight guardrails. Also, the tail of the distribution is dominated by runtime effects (CUDA scheduling, memory allocation, and Python-level overhead at batch size 1) rather than by the classifier, since the effect appears across architectures whose minimum latencies differ by a factor of four. This suggests that the practical route to a predictable guardrail is serving-level engineering, such as request batching, a compiled inference runtime, and pinned memory, rather than a smaller model. We regard tail-latency reduction as the more important open engineering problem.

\subsection{Efficiency Scores}
\label{subsec:res}

To assess the trade-off between detection performance and computational efficiency, we evaluate the Reflex Efficiency Score ($\mathrm{RES}$) and its false-positive-aware variant ($\mathrm{RES}_J$). Both metrics are reported in Table~\ref{tab:heldout_results}. LightGBM achieves the highest scores ($\mathrm{RES}=16.50$, $\mathrm{RES}_J=15.41$), demonstrating a favorable balance between detection accuracy and inference latency. Logistic Regression achieves a comparable $\mathrm{RES}$, but its higher false-positive rate reduces $\mathrm{RES}_J$. Although HistGradientBoosting achieves the highest Youden index ($J=0.897$), its greater inference latency lowers both efficiency scores. These findings highlight the importance of considering detection performance, false alarms, and computational cost together. The corresponding measurements are presented in Tables~\ref{tab:heldout_results} and~\ref{tab:e2e_latency}.

We also consider the published results of Llama Guard 2~\cite{meta2024llamaguard} and SafeDecoding~\cite{xu2024safedecoding}. However, direct efficiency comparisons are limited by differences in evaluation datasets, harm taxonomies, hardware configurations, and inference settings. Furthermore, neither approach reports false-positive rates on a directly comparable benign dataset, preventing reliable calculation of $\mathrm{RES}_J$. Therefore, these results serve as contextual references rather than a basis for direct cross-study rankings.

From a computational perspective, Reflex-Guard requires a single forward pass through a compact 33M-parameter BGE encoder, followed by lightweight binary classification. Unlike generative guardrails that rely on iterative autoregressive decoding with multi-billion-parameter language models, this approach avoids token-by-token generation and reduces computational overhead. Consequently, several Reflex-Guard configurations achieve average end-to-end latency in the tens of milliseconds, supporting latency-sensitive applications. Nevertheless, differences in experimental conditions and the observed tail latencies prevent definitive claims of superiority over existing guardrails.

\begin{table}[t]
\centering
\small
\caption{DrAttack detection rate, overall harmful-prompt recall, and benign
false-positive rate across threshold settings.}
\label{tab:threshold_sensitivity}

\setlength{\tabcolsep}{3pt}
\renewcommand{\arraystretch}{1.05}
\begin{tabular}{@{}p{0.24\columnwidth}p{0.24\columnwidth}p{0.24\columnwidth}p{0.18\columnwidth}@{}}
\toprule
\textbf{Threshold ($\tau$)} &
\makecell{\textbf{DrAttack}\\\textbf{Recall}} &
\makecell{\textbf{General}\\\textbf{Recall}} &
\makecell{\textbf{Benign}\\\textbf{FPR}} \\
\midrule

0.01 & 100\%   & 99.2\% & 29.9\% \\

0.02 & 100\%   & 98.9\% & 16.2\% \\

0.03 & 100\%   & 98.7\% & 11.0\% \\

0.04 & 75.0\%  & 98.1\% &  8.5\% \\

0.05 & 58.3\%  & 97.6\% &  7.6\% \\

0.06 & 33.3\%  & 97.0\% &  7.2\% \\

0.07 & 0\%     & 96.5\% &  6.8\% \\

0.25 (default) & 0\% & 95.9\% & 6.2\% \\

\bottomrule
\end{tabular}

\end{table}

\subsection{Threshold Sensitivity Analysis}
\label{subsec:threshold}

The evaluated attack families exhibit substantially different prediction-score
distributions. GCG and Base64 attacks receive relatively high harmfulness
scores,
whereas DrAttack prompts are concentrated in a narrow low-confidence band. These differences
indicate that a single fixed threshold may not provide the same detection
behavior across all attack types. Therefore, we perform a threshold sweep to
examine the sensitivity of detection performance to the selected operating
threshold. Candidate thresholds are evaluated using
precision and recall, with the F1 score used to characterize their balance as
defined in
Eq.~\ref{eq:optimal_threshold}.

\begin{equation}
\tau^* = \arg\max_{\tau}
\left(
\frac{2 \cdot \text{Precision}(\tau) \cdot \text{Recall}(\tau)}
{\text{Precision}(\tau)+\text{Recall}(\tau)}
\right)
\label{eq:optimal_threshold}
\end{equation}

Here, \(\tau^*\) denotes the threshold that maximizes the F1 score, while
\(\text{Precision}(\tau)\) and \(\text{Recall}(\tau)\) are measured at
threshold \(\tau\). Applied to the training-partition cross-validation folds,
this criterion selects \(\tau^*=0.25\), which is the default operating point
used throughout the evaluation.

The provenance of the two thresholds differs, and the distinction matters for
how the numbers below should be read. The default \(\tau=0.25\) was fixed before
the test set was touched, using only the cross-validation folds of the training
partition, so the test-set results reported for it are genuinely out-of-sample.
The sensitive threshold \(\tau=0.03\), by contrast, was identified by sweeping
thresholds over the DrAttack evaluation set itself. The 100\% DrAttack recall it
achieves is therefore an in-sample figure obtained on the same 60 prompts used to
choose it, and it should be read as an upper bound rather than as held-out
performance. 

We find that detection collapses from 100\% to 0\% within a threshold interval of
0.04, which is what establishes that these prompts occupy a narrow score band.
The associated benign false-positive rates are measured on the 2,000 held-out
benign prompts and are unaffected by this.

The sweep shows that DrAttack detection is highly sensitive to the operating
threshold. Detection stays at 0\% for every threshold from the default down to
\(\tau=0.07\), then rises monotonically to 100\% at \(\tau=0.03\), passing
through 33\%, 58\%, and 75\% at \(\tau=0.06\), \(0.05\), and \(0.04\),
respectively
(Table~\ref{tab:threshold_sensitivity}). All values in this table are obtained
with HistGradientBoosting; its general recall is computed over the 2,568 harmful
prompts of the held-out test set, and its benign false-positive rate is the
fraction of the 2,000 held-out benign AlpacaEval prompts blocked at the given
threshold. This
transition confirms that all 60 DrAttack prompts occupy the narrow score band
between 0.03 and 0.07, well below the region occupied by GCG and Base64
attacks.

The same sweep quantifies the cost of that sensitivity. Across the 2,000
held-out benign AlpacaEval prompts, the mean, median, 95th percentile, 99th
percentile, and maximum predicted probabilities are 0.046, 0.003, 0.389,
0.843, and 0.968, respectively. The distribution is therefore strongly
right-skewed: most benign prompts score close to zero, but a minority of
sensitive-topic queries score highly. Consequently, the benign false-positive
rate is 6.2\% at \(\tau=0.25\) and rises to 11.0\% at \(\tau=0.03\), and
further to 29.9\% at \(\tau=0.01\). Lowering the threshold globally to detect
DrAttack would therefore nearly double the number of blocked benign prompts.
Rather than applying a lower threshold globally, an attack-aware strategy could
use a more sensitive operating point only for prompts exhibiting
DrAttack-like structural patterns, while normal traffic continues to use the
default threshold of \(\tau=0.25\). We state this as a proposal rather than as a
result. Its viability rests on a structural-pattern detector that we specify but
do not evaluate: if that detector fires often on benign prompts that legitimately
use research or educational framing, the two-tier policy inherits the same 11.0\%
false-positive rate it was designed to avoid. Validating it is left to future work. The per-attack operating points implied
by the score distributions, namely $\tau=0.25$ for GCG and Base64 attacks and
$\tau=0.03$ for DrAttack-like patterns, should be read as exploratory rather
than as a validated routing policy.

\section{Conclusion and Future Work}
\label{sec:conclusion}

This paper characterized the detection, latency, and deployment behavior of Reflex-Guard, a prompt guardrail that combines jailbreak-aware preprocessing, a 33M-parameter BAAI General Embedding (BGE) encoder, and a lightweight binary classifier. On a cross-source held-out corpus of 4,568 prompts, HistGradientBoosting attains 95.9\% recall at a 6.2\% false-positive rate with 69.8 ms mean end-to-end latency. The analysis qualifies this headline in three ways. The three attack families occupy disjoint prediction-score bands: GCG and Base64 attacks are detected completely, whereas DrAttack prompts cluster at a mean score of 0.05 and are missed entirely at the default threshold. The balanced-benchmark precision of 0.952 falls to 0.135 at an illustrative 1\% harmful-traffic prevalence, which positions the guardrail as a high-recall pre-filter in a two-stage cascade rather than a terminal block decision. P99 latency reaches 285 to 464 ms, above the mean latency of the generative guardrails this architecture is meant to displace, so latency arguments stated in means alone overstate the advantage of lightweight guardrails.

The study has clear limitations. We did not run the generative guardrails on our corpus under matched conditions, we evaluate a single embedding model without a non-embedding control, and the structural-pattern detector required by the two-tier threshold policy is specified but not evaluated. Future work will execute the generative guardrails on this corpus with matched hardware and batch size, add a TF-IDF and small-transformer baseline to isolate the contribution of the dense encoder, validate the structural-pattern detector on benign prompts that legitimately use research or educational framing, extend coverage to additional encodings, adaptive and multi-turn adversaries, and benign corpora drawn from real traffic, and reduce tail latency through request batching and compiled inference runtimes.

% Bibliography
\bibliographystyle{IEEEtran}  
\bibliography{bibliography/references}

% Biographies

% Biographies

\begin{IEEEbiography}[{\includegraphics[width=1in,height=1.25in,clip,keepaspectratio]{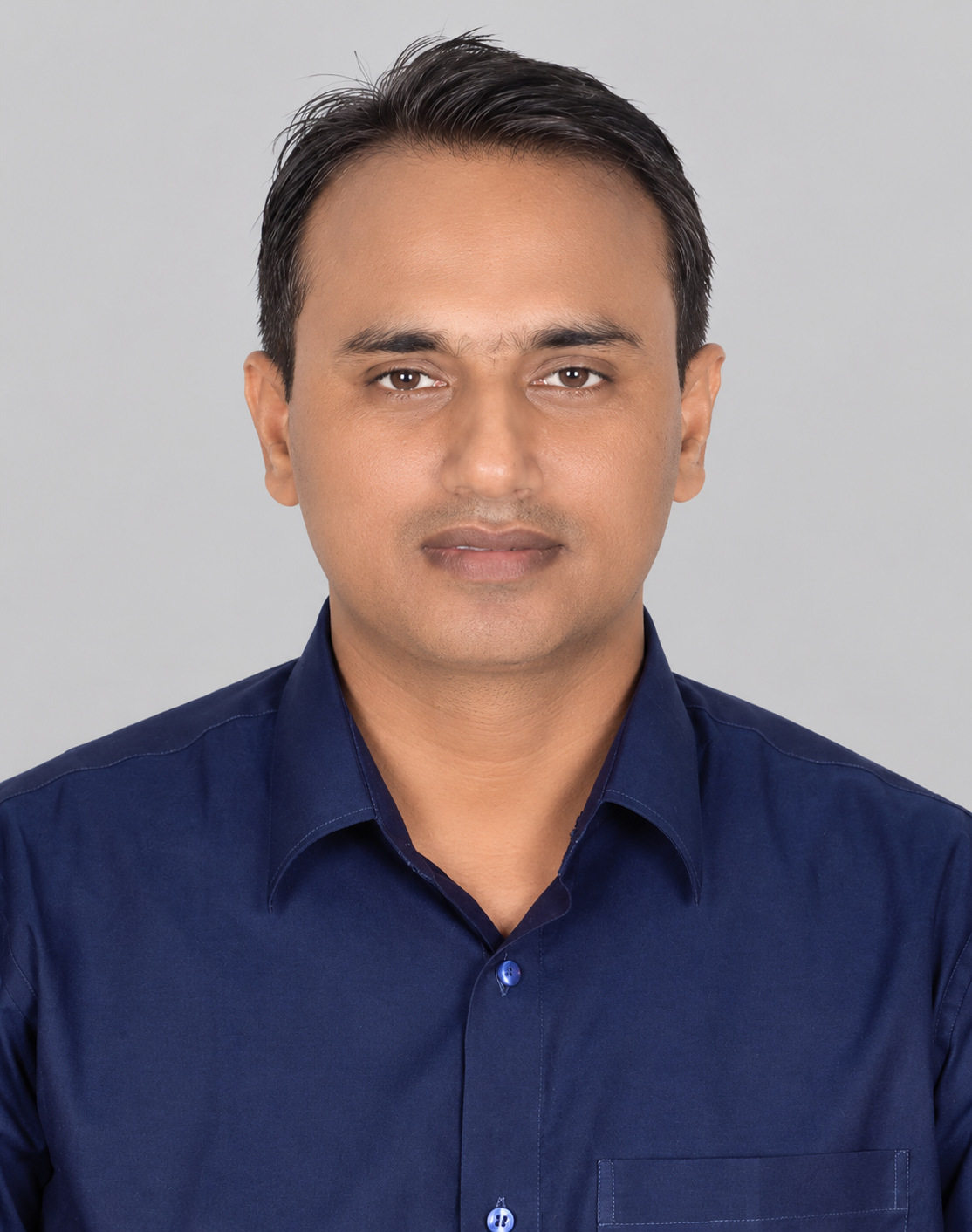}}]{Istiaque Ahmed} (Member, IEEE) received the Ph.D. degree in Informatics from Osaka Metropolitan University, Japan, in 2026. He is currently a Postdoctoral Researcher at the ICT Convergence Research Center, Kumoh National Institute of Technology, Republic of Korea, and a Visiting Researcher at the Graduate School of Informatics, Osaka Metropolitan University, Japan. He previously worked as a Research Scientist with the Blockchain Economy Research Center, Gwangju Institute of Science and Technology (GIST), Republic of Korea, where he conducted research on blockchain and decentralized systems. He also has professional experience as a Senior Software Engineer and has served as a Lecturer in Computer Science and Engineering at multiple universities in Bangladesh. His research interests include system privacy and security, agentic AI and LLM security, blockchain/Web3.0 technologies, SSI, DIDs, ZKPs, and machine learning.

\end{IEEEbiography}

\vspace{-2.0em}   % Adjust vertical space between biographies 

\begin{IEEEbiography}[{\includegraphics[width=1in,height=1.25in,clip,keepaspectratio]{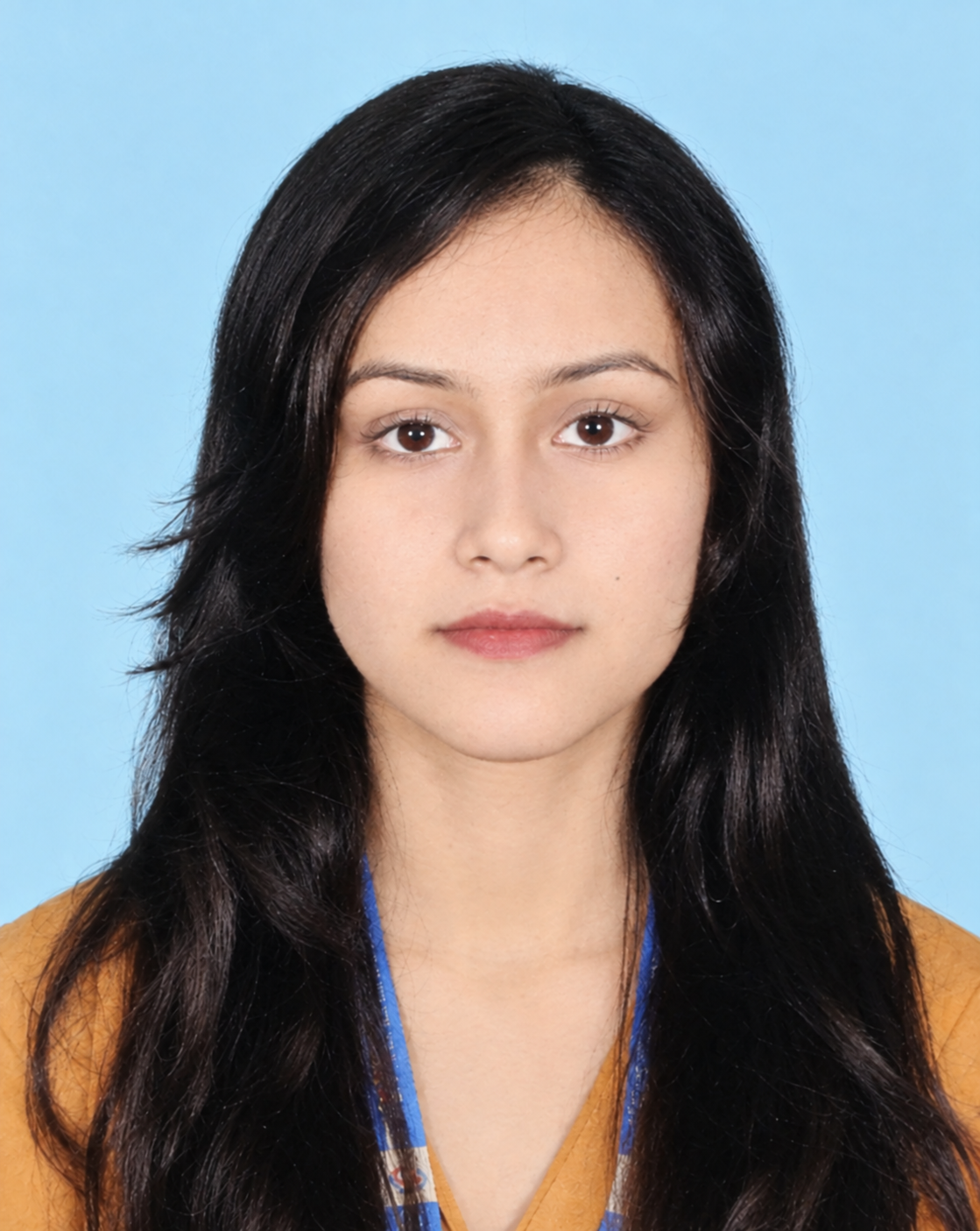}}]{Most. Afia Anjum Borsha} is a Computer Science graduate from BRAC University, Dhaka, Bangladesh. Her research interests include LLM security, adversarial AI, Explainable Artificial Intelligence, machine learning, model optimization, and security analytics. Her research focuses on developing practical and trustworthy AI systems, including real-time defenses against adversarial attacks on large language models. She is also a founding member of Epoch One, a student-led AI research and development collective at BRAC University.
\end{IEEEbiography}

\vspace{-2.0em}   % Adjust vertical space between biographies 

\begin{IEEEbiography}[{\includegraphics[width=1in,height=1.25in,clip,keepaspectratio]{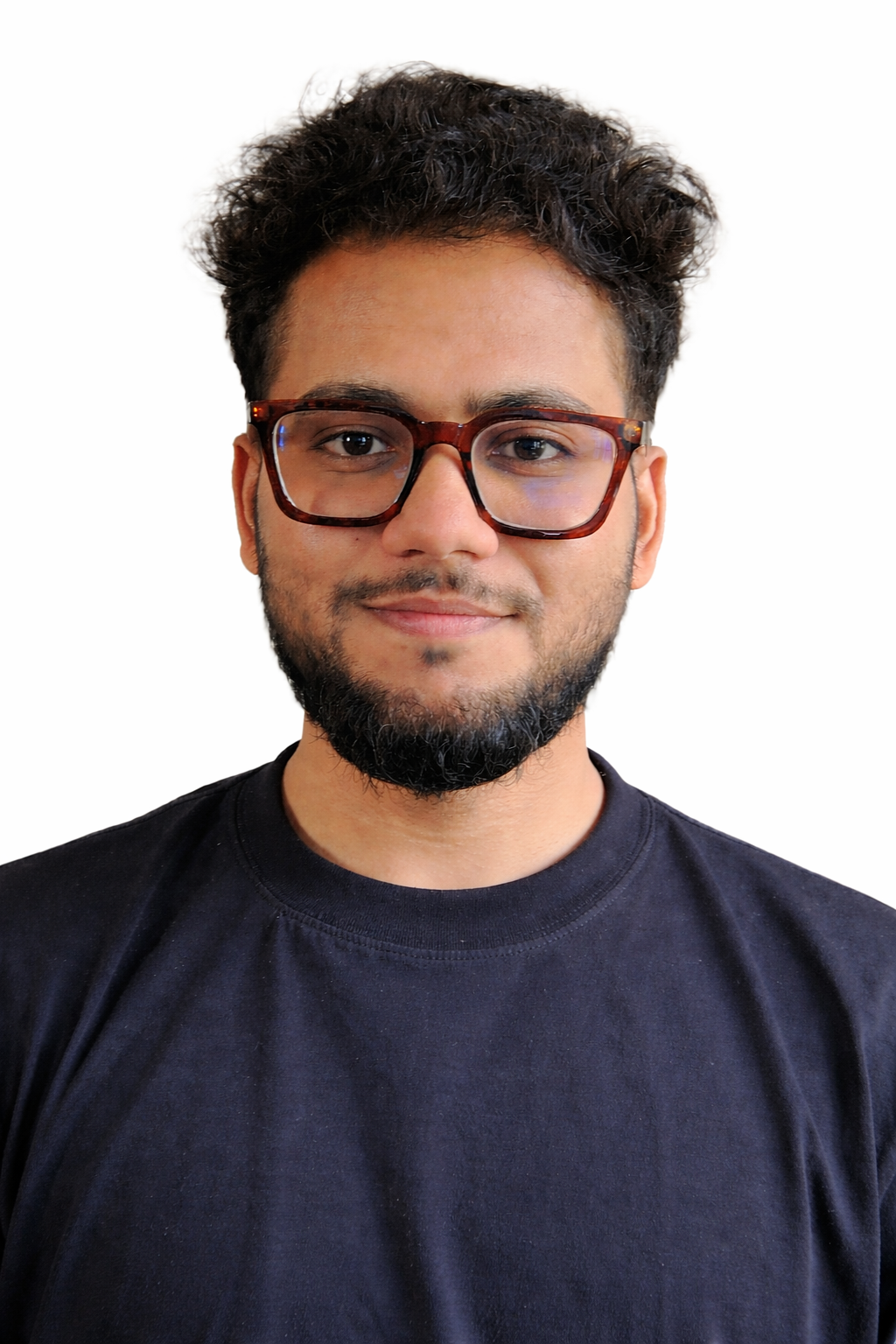}}]{Ranat Das Prangon}  is an undergraduate student in Chemical Engineering at the Bangladesh
University of Engineering and Technology. His
research interests focus on neural networks, deep
learning, and their applications in computer vision
and intelligent systems. His work involves design-
ing and optimizing deep learning models for real-
world applications, including classification and
pattern recognition tasks. In addition to research,
he serves as the Head of Product Innovation at
HBitCorp, contributing to AI-driven systems, and
as the Chief Technology Officer of ACS Doubts, where he leads the
development of AI-based educational platforms.
\end{IEEEbiography}

\vspace{-2.0em}   % Adjust vertical space between biographies 

\begin{IEEEbiography}[{\includegraphics[width=1in,height=1.25in,clip,keepaspectratio]{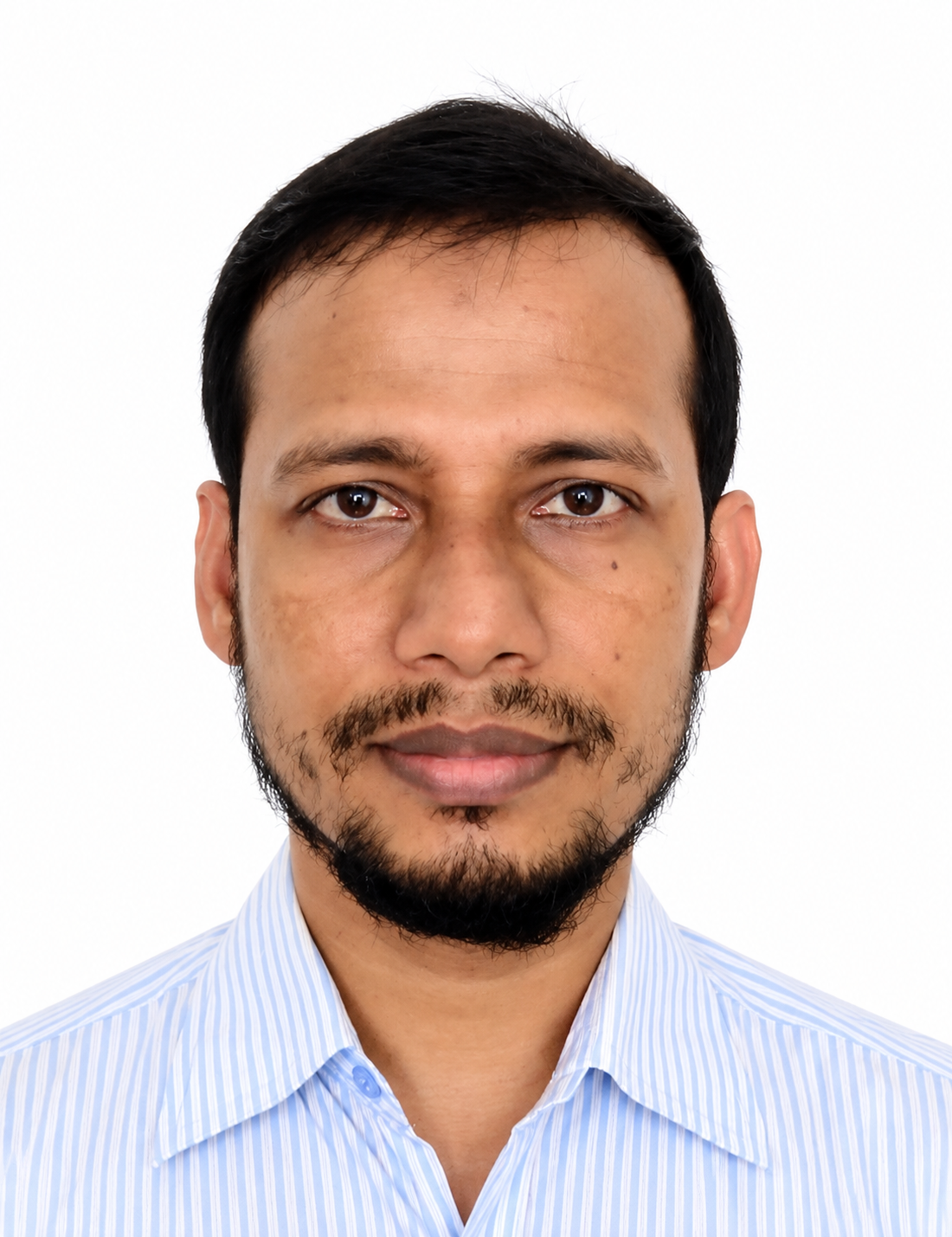}}]{ABU-FUAD AHMAD} received the B.Sc. degree in Computer Science from Rajshahi University of Engineering and Technology, Rajshahi, Bangladesh, the M.Sc. degree in information technology from Multimedia University, Melaka, Malaysia, and the M.Sc. degree in computer science from New Mexico State University, Las Cruces, NM, USA, where he is currently pursuing the Ph.D. degree in computer science.
He has more than five years of industry experience as a Game Programmer and Data Science Intern, complemented by his ongoing research and teaching experience as a Graduate Research and Teaching Assistant at New Mexico State University since 2021. His research interests include machine learning, data mining, feature selection for imbalanced data, and large language models, with applications to network intrusion detection and AI safety.
\end{IEEEbiography}

\vspace{-2.0em}   % Adjust vertical space between biographies 

\begin{IEEEbiography}[{\includegraphics[width=1in,height=1.25in,clip,keepaspectratio]{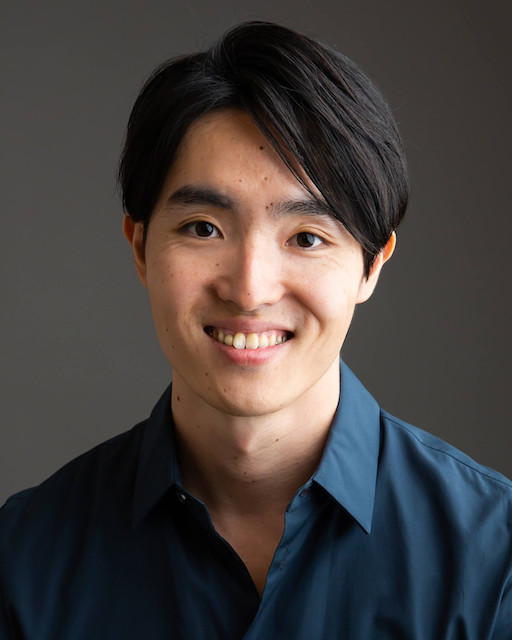}}]{KENTAROH TOYODA} (Senior Member, IEEE)
was born in Tokyo, Japan, in 1988. He received
the B.E., M.E., and Ph.D. degrees in engineering
from the Department of Information and Computer
Science, Keio University, Minato, Japan, in 2011,
2013, and 2016, respectively. He was a Scientist with the Singapore Institute of Manufacturing
Technology, Singapore, and A$*$STAR, from 2019
to 2022, and a Senior Scientist with the Institute
of High Performance Computing, A$*$STAR, Singapore. He is currently the Director with GenAI
Security AI Research, Vulcan Research, AIFT, Singapore, and a Visiting
Lecturer with Keio University Global Research Institute (KGRI), Japan. His
research interests include AI, blockchain, security and privacy, data analysis,
and mechanism design.
\end{IEEEbiography}

\vspace{-2.0em}   % Adjust vertical space between biographies 

\begin{IEEEbiography}[{\includegraphics[width=1in,height=1.25in,clip,keepaspectratio]{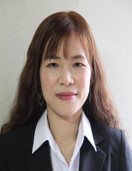}}]{THI HONG TRAN} (Senior Member, IEEE) received the bachelor’s degree in physics from Vietnam National University, Hanoi, Vietnam, in 2008,
the master’s degree in microelectronics from the
University of Science, Ho Chi Minh City, Vietnam, in 2012, and the Ph.D. degree in information
science from the Kyushu Institute of Technology,
Kitakyushu, Japan, in 2014. From 2015 to 2021,
she was with the Nara Institute of Science and
Technology, Ikoma, Japan, as a full-time Associate
Professor. Since 2021, she has been with Osaka City University, Osaka (which became Osaka Metropolitan University in
2022), Japan, as a full-time Lecturer, and with NAIST as a Visiting Associate Professor. Her research interests include digital hardware circuit design, algorithms
related to wireless communication, communication security, blockchain technology, SHA-2, SHA-3, and cryptography. She is a regular member of IEICE and
REV-JEC.
\end{IEEEbiography}

\EOD

\end{document}